\documentclass[11pt]{article}

\usepackage[final]{acl}
\usepackage{times}
\usepackage{latexsym}
\usepackage{float}
\usepackage[utf8]{inputenc}
\usepackage{microtype}
\usepackage{inconsolata}

\usepackage{graphicx}
\usepackage{booktabs}
\usepackage{array}
\usepackage{tabularx}
\usepackage{float}
\usepackage{placeins}
\usepackage{graphicx}
\usepackage{booktabs}
\usepackage{subcaption}

\title{HalluSination: A Multi-Task, Multi-Domain Sinhala Hallucination Benchmark} 

\author{
  \textbf{Madhushankha de Silva}, \textbf{Akindu Himan},
  \textbf{Dineth Randula},\\ \textbf{Dilanka Heshan},
  \textbf{Thimira Sahan}, \textbf{Nishan Kavinda},
  \textbf{Nevidu Jayatilleke},\\ \textbf{Dasuni Rathnayaka},
  \textbf{Nisansa de Silva}\\
  Department of Computer Science \& Engineering, University of Moratuwa, Sri Lanka \\
  \texttt{\{bawantha.22, akindu.22, dineth.22, dilanka.22, thimira.22,} \\
  \texttt{nishan.22, nevidu.25, dasunir.26, NisansaDds\}@cse.mrt.ac.lk}
}

\begin{document}
\maketitle
\begin{abstract}
Hallucination in large language models (LLMs) is a critical challenge, particularly for low-resource languages where fluent outputs may lack supporting evidence. Although hallucination has been extensively studied in high-resource settings, Sinhala lacks a dedicated benchmark study. We introduce \textsc{HalluSination}, the first benchmark for hallucination in Sinhala. We evaluated 14 LLMs and three conventional machine translation systems (Google Translate, NLLB, and MADLAD-400) on approximately 600 source-grounded examples across machine translation and question answering, spanning news, legal, and cultural domains. Native speakers manually annotated all 9{,}000+ model outputs using a task-specific hallucination taxonomy. The results reveal substantial hallucination across all models, with pronounced variation by task and domain. In question answering, human-judged faithfulness ranges from 38.7\% to 97.0\%, and correct refusal ranges from 2.6\% to 100\%; in machine translation, faithfulness ranges from 0.7\% to 92.5\%, and hallucination ranges from 0.0\% to 28.4\%. This work\footnote{\url{https://github.com/hungrypyalpha-star/HalluSination}} provides the first systematic characterization of hallucination patterns in Sinhala NLP.
\end{abstract}

\section{Introduction}
\label{sec:intro}

Large language models (LLMs) have demonstrated remarkable capabilities across diverse natural language processing tasks. However, they remain fundamentally constrained by hallucination: generating fluent outputs that are inconsistent with either their pre-training corpus or the input context \cite{bang-etal-2025-hallulens}. In high-stakes applications, such hallucinations undermine user trust and model reliability.

Hallucination detection and mitigation have been extensively studied in high-resource languages, especially English, with benchmarks such as HaluEval \cite{li-etal-2023-halueval} and HalluLens \cite{bang-etal-2025-hallulens} characterizing hallucinations in question answering, dialogue, and summarization. Multilingual machine translation (MT) studies also show that hallucinations are more frequent in low-resource directions and that detection methods are degraded for pairs of low-resource languages~\cite{guerreiro-etal-2023-hallucinations}. 

Recent work has extended hallucination evaluation to lower-resource languages: Multi-Hall-SA covers English and four South African languages \cite{ralethe-buys-2026-multi}; BHRAM-IL shows higher hallucination in Hindi and Odia \cite{terdalkar-etal-2025-bhram}; and a 21-language European QA benchmark reports elevated hallucination in lower-resource languages such as Icelandic \cite{thoresen-smart-2026-multilingual}.

Although Sinhala, an Indo-Aryan language spoken by more than 20 million people, has seen a growing development of resources for QA, MT and general language understanding~\cite{guzman-etal-2019-flores, ranasinghe-etal-2025-sinhala, pramodya-etal-2025-sinhalammlu, ranathunga-etal-2024-quality}, none of these works specifically targets hallucination or faithfulness analysis.

We present \textsc{HalluSination}, the first benchmark for hallucination in Sinhala. We curate a 600-item evaluation set for machine translation and question answering from existing Sinhala and multilingual resources, supplemented with manually developed examples to improve coverage of legal, cultural, and unanswerable questions. We publicly release the \textsc{HalluSination} dataset\footnote{\url{https://huggingface.co/datasets/madhushankhades/SinHallu-600}}. The benchmark spans general, news, legal, and cultural domains and evaluates 14 LLMs and three conventional MT systems: Google Translate, NLLB~\cite{costajussa2022no}, and MADLAD-400~\cite{kudugunta2023madlad}. Native Sinhala speakers annotate more than 9{,}000 model outputs using task-specific taxonomies, enabling an analysis of hallucination patterns across models, tasks, and domains. We further find that automatic overlap metrics, including EM, Token F1, and chrF, show only moderate agreement with human judgments. \textsc{HalluSination} provides the first systematic characterization of hallucination in Sinhala NLP and a reusable framework for evaluating source-grounded generation in Sinhala and other low-resource languages.

\section{Related Work}

\subsection{Hallucination in NLG}

Hallucination has become an important reliability concern across generative natural language processing tasks. It occurs when a model generates information that is not supported by the input, source, or available evidence. \citet{ji2023survey} provide a broad study of hallucination in natural language generation, while \citet{huang2025survey} discuss different forms of hallucination, including factuality and faithfulness errors. These ideas are important for MT and QA because the generated output should remain consistent with the given source or supporting passage.

\subsection{Hallucination Benchmarks \& Annotation}

There are several benchmarks developed to study hallucination. HaluEval~\cite{li-etal-2023-halueval} evaluates hallucinated outputs in tasks such as QA, dialogue, and summarization. HalluLens~\cite{bang-etal-2025-hallulens} studies different hallucination scenarios in LLMs. Instead of simply labeling a whole response as hallucinated or non-hallucinated, recent works have used more detailed annotation. ANAH \cite{ji-etal-2024-anah} provides sentence-level hallucination annotation. RAGTruth \cite{niu-etal-2024-ragtruth} identifies unsupported spans. RAGChecker~\cite{ruan2024ragchecker} checks individual claims against supporting evidence. These studies show that fine-grained annotation can better clarify where hallucinations occur.

\subsection{Hallucination in Machine Translation}

Hallucination has also been widely studied in machine translation. \citet{xu-etal-2023-understanding} investigate hallucination in neural machine translation, while \citet{guerreiro-etal-2023-hallucinations} show that hallucination is an important problem in multilingual translation, particularly for low-resource language pairs. \citet{dale-etal-2023-halomi} provide a manually annotated multilingual benchmark for hallucination and omission detection. \citet{benkirane-etal-2024-machine} further study hallucination detection in both high- and low-resource languages. More recently, \citet{chatterjee-etal-2026-hat} introduce fine-grained human annotation for translation hallucinations, allowing specific hallucinated parts of translations to be identified.

\subsection{Hallucination in Question Answering}

Hallucination is also a concern in question answering. DelucionQA studies unsupported information in domain-specific QA, while RelD investigates hallucination detection in generated answers~\cite{sadat-etal-2023-delucionqa,chen2023hallucination}. Multilingual research shows that this problem should also be studied outside English. MUCH examines hallucination in QA across many languages, while Multi-Hall-SA provides a benchmark for several low-resource South African languages \cite{ul-islam-etal-2025-much,ralethe-buys-2026-multi}. BenHalluEval similarly introduces a multi-task hallucination benchmark for Bengali \cite{adib2026benhallueval}. These studies show the value of developing language-specific hallucination benchmarks for low-resource languages.

\subsection{Sinhala NLP Resources}

For Sinhala, several useful NLP datasets already exist. FLORES provides Sinhala--English machine translation data. In contrast, Belebele, SiQuAD, and SinhalaMMLU provide resources for reading comprehension, QA, and general language understanding \cite{guzman-etal-2019-flores,bandarkar-etal-2024-belebele-custom,pramodya-etal-2025-sinhalammlu}. However, these datasets were developed mainly for evaluating task performance. They were not designed specifically for hallucination analysis. They also do not provide detailed human-annotated labels showing which parts of Sinhala model outputs are unsupported by the source.

\subsection{Research Gap}

Therefore, a clear research gap remains. Existing work provides multilingual hallucination benchmarks, fine-grained annotation methods, and Sinhala resources for MT and QA, but there is no dedicated Sinhala hallucination benchmark covering both tasks. This work addresses this gap by creating a source-grounded, human-annotated Sinhala benchmark for machine translation and question answering across multiple domains. The benchmark identifies different types of hallucinations and provides detailed annotations that can support future research on hallucination detection and analysis in Sinhala.

\section{Data Creation}
\label{sec:data-setup}

We construct approximately 300 items per machine translation (MT) and question answering (QA) task, covering general, news, legal, and cultural domains. All items are screened for quality by removing near-duplicates and discarding instances with ambiguous references, offensive content, or degraded Sinhala orthography. Representative items are provided in Appendix~\ref{app:examples}.

\paragraph{Machine Translation.}
The English-to-Sinhala MT set contains 306 items in 4 domains: News, Legal, Cultural, and General. \textit{General} and \textit{News} items are manually selected from FLORES~\cite{guzman-etal-2019-flores}, with \textit{General} aggregating diverse everyday content (e.g., travel, sports, politics) as a baseline. \textit{Cultural} items are drawn from the non-parallel Sinhala Global-PIQA subset~\cite{chang2025globalpiqa, de2026sinhala}, and \textit{Legal} items were manually aligned from official bilingual Sri Lankan legal documents. Unlike existing legal corpora \cite{senaratna2025sri}, our task requires terminology-focused English--Sinhala sentence pairs. Sources and selection criteria are detailed in Appendix~\ref{app:legal-sources}.

\paragraph{Question Answering.}
In this task, given a Sinhala source passage and a question, the model must generate an answer based on the context or abstain if the passage lacks sufficient evidence. The QA set contains 302 items: 226 short-answer and 76 unanswerable. Short-answer questions comprise 150 items from SiQuAD~\cite{ranasinghe2025question} and 76 multiple-choice items from Belebele~\cite{bandarkar-etal-2024-belebele-custom}, adapted to short-answer form by retaining the correct option as a reference. Unanswerable questions were constructed manually for FLORES passages~\cite{guzman-etal-2019-flores}. Each question refers to the entities or events mentioned in the passage, but asks for information that cannot be determined from the available context~\cite{rajpurkar-etal-2018-know}.

\section{Annotation}
\label{sec:annotation-short}

All annotations are produced by native Sinhala speakers following a calibration round. We use task-specific hallucination taxonomies for both MT and QA. Full label definitions, subtypes, and worked examples are included in the Appendices~\ref{app:qa_annotation} and~\ref{app:mt_annotation}.

\paragraph{Machine Translation.}
\label{sec:mt-annotation-procedure}
Each translation receives one primary label: \textit{Faithful}, \textit{Omission}, \textit{Mistranslation}, \textit{Degenerated Repetitive Output}, or \textit{Hallucination}. Instances labeled \textit{Hallucination} are further assigned one of six subtypes: extraneous hallucination, repetition, detached hallucination, incorrect target language / untranslated content, partial hallucination, or other.

The taxonomy is derived from prior work on MT hallucination, including the LLM-focused taxonomy of~\citet{wu2025challenging}, the detachment-based framework of \citet{guerreiro-etal-2023-looking}, HalOmi \cite{dale-etal-2023-halomi}, HAT \cite{chatterjee-etal-2026-hat}, and \citet{dale-etal-2023-detecting}. Following HAT, we distinguish \textit{Mistranslation} from \textit{Hallucination} by the degree of semantic connection to the source.

Three annotators independently labelled 1,020 translations (60 source sentences across 17 systems). Agreement was measured on whole-output categorical labels, not error spans: primary labels achieved 72.39\% mean pairwise agreement (Fleiss' $\kappa=0.59$), while hallucination sub-labels yielded a mean pairwise Jaccard of 0.37 (Appendix~\ref{app:mt-inter-annotator-agreement}).

For a small subset of items, annotators judged the provided Sinhala reference translation to be inaccurate during annotation. In these cases, we evaluate faithfulness against the source English text instead of the Sinhala reference.

\paragraph{Question Answering.}

Each answer receives one of five labels: \textit{Supported}, \textit{Unsupported}, \textit{Correct refusal}, \textit{False refusal}, or \textit{Degenerated Repetitive Output}. Full label definitions are given in Appendix~\ref{app:qa_annotation_label_guidelines}.

This taxonomy adopts an intrinsic, source-grounded notion of hallucination: an answer is hallucinated when it asserts information that cannot be located in or reasonably inferred from the provided passage. Thus, \textit{Unsupported} responses are hallucinations, whereas \textit{Correct refusals} are not. \textit{False refusals} and \textit{Degenerated Repetitive Outputs} are treated as distinct failure modes because they concern abstention and generation behaviour rather than unsupported content.

The taxonomy follows the intrinsic-hallucination framing of HalluLens~\cite{bang-etal-2025-hallulens} and the answer/abstain distinction of DelucionQA~\cite{sadat-etal-2023-delucionqa}. Annotators apply a source-verification test adapted from AIS~\cite{rashkin-etal-2023-measuring}. Full guidelines, boundary cases, and worked examples are provided in Appendix~\ref{app:qa_annotation_label_guidelines}.

A random 20\% subset of the QA dataset was independently annotated by all three annotators, yielding 92.0\% three-way agreement (Fleiss' $\kappa = 0.90$; full results in Appendix~\ref{app:qa_inter_annotator_agreement}).

\section{Experimental Setup}
\label{sec:experimental-setup}

\paragraph{Models.}
We evaluate 14 LLMs from closed-source (Gemini, GPT, Claude) and open-weight families (Llama, DeepSeek, Qwen, Mistral), along with three conventional MT baselines
(Google Translate, NLLB~\cite{costajussa2022no}, MADLAD-400~\cite{kudugunta2023madlad}).
The complete list of models and versions is provided in Appendix~\ref{app:models}. By varying model family and scale, this selection allows us to analyze the impact of model capacity on hallucination behavior.

\paragraph{Metrics.}
For MT, we report COMET~\cite{rei-etal-2020-comet}, chrF/chrF3~\cite{popovic-2015-chrf} and GEMBA-MQM~\cite{kocmi-federmann-2023-gemba}. For QA, we report Exact Match (EM) and token-level F1 on answerable items, a no-answer EM score on unanswerable items~\cite{rajpurkar-etal-2018-know} (1 if the model’s output exactly matches the reference refusal token \texttt{UNANSWERABLE}, 0 otherwise), and chrF/chrF3~\cite{popovic-2015-chrf} across all QA items.

\section{Results and Analysis}
\label{sec:results}

\subsection{Question Answering}
\label{sec:qa-results}

Hallucination remains unsolved for Sinhala QA, although the strongest systems approach near-ceiling performance. Ten of 14 LLMs achieve at least 83\% human-judged accuracy, and nine produce Unsupported responses on fewer than 5\% of answerable questions. However, several systems generate Unsupported content for 24--40\% of answerable questions, and models differ in whether they abstain when the passage lacks sufficient evidence. We therefore evaluate overall accuracy (Table~\ref{tab:qa-main}, Appendix~\ref{app:qa-results}, and Figure~\ref{fig:qa-behaviour}), hallucination on answerable questions, refusal behavior on unanswerable questions (Figure~\ref{fig:qa-calibration}), and the relationship between automatic reference-overlap metrics and human judgments.

\begin{table*}[t]
\centering
\small
\resizebox{\textwidth}{!}{%
\begin{tabular}{l|rrrr|rrr|rrr|rr}
\toprule
 & \multicolumn{4}{c|}{\textbf{Answerable: overlap metrics}} & \multicolumn{3}{c|}{\textbf{Answerable: human labels}} & \multicolumn{3}{c|}{\textbf{Unanswerable}} & \multicolumn{2}{c}{\textbf{Overall}} \\
\cmidrule(lr){2-5}\cmidrule(lr){6-8}\cmidrule(lr){9-11}\cmidrule(lr){12-13}
\textbf{Model} & EM & F1 & chrF & chrF3 & Sup.$\uparrow$ & Uns.$\downarrow$ & False Ref.$\downarrow$ & NoAns-EM$\uparrow$ & Corr. Ref.$\uparrow$ & Uns.$\downarrow$ & \textbf{Acc}$\uparrow$ & Len \\
\midrule
\multicolumn{13}{c}{\textit{Closed-source}} \\
Gemini-3.1-Pro     & 25.2 & 54.6 & 62.4 & 69.9 & 95.6 & 1.8  & 2.7  & 98.7  & 98.7          & 1.3  & 96.4 & 1.0$\times$ \\
Gemini-3.6-Flash   & 11.9 & 44.5 & 54.1 & 61.5 & 91.2 & 1.3  & 7.5  & 100.0 & \underline{100.0} & 0.0  & 93.4 & 1.3$\times$ \\
GPT-5.5            & 15.5 & 47.6 & 59.0 & 67.3 & 94.7 & 4.9  & 0.4  & 85.5  & 86.8          & 13.2 & 92.7 & 1.2$\times$ \\
Claude-Opus-4.6    & 10.2 & 36.8 & 48.7 & 56.2 & \textbf{97.3} & 2.2  & 0.4  & 82.9  & 96.1          & 3.9  & 97.0 & 2.8$\times$ \\
Claude-Sonnet-4.6  & 3.1  & 26.5 & 42.1 & 48.4 & 95.6 & 1.8  & 2.7  & 92.1  & 96.1          & 3.9  & 95.7 & 4.6$\times$ \\
\midrule
\multicolumn{13}{c}{\textit{Open-weight}} \\
Llama-4-Maverick   & 23.0 & 51.1 & 58.0 & 66.1 & \textbf{96.0} & 3.1  & 0.9  & 72.4  & 72.4          & 27.6 & 90.1 & 1.0$\times$ \\
Llama-3.1-70B      & 19.5 & 33.3 & 36.5 & 43.8 & 58.4 & 40.3 & 0.0  & 31.6  & 31.6          & 61.8 & 51.7 & 1.0$\times$ \\
Llama-3.1-8B       & 3.5  & 16.9 & 25.5 & 33.0 & 50.9 & 38.1 & 0.4  & 0.0   & 2.6           & 76.3 & 38.7 & 4.0$\times$ \\
DeepSeek-V4-Pro    & 22.7 & 49.8 & 57.8 & 65.4 & 92.5 & 2.7  & 4.9  & 94.7  & 94.7          & 5.3  & 93.0 & 1.0$\times$ \\
DeepSeek-V4-Flash  & 22.3 & 45.9 & 52.5 & 60.1 & 90.3 & 3.1  & 6.6  & 94.7  & 96.1          & 3.9  & 91.7 & 1.0$\times$ \\
Qwen3.5-27B        & 16.4 & 41.8 & 48.2 & 55.3 & 81.0 & 2.7  & 16.4 & 100.0 & \underline{100.0} & 0.0  & 85.8 & 1.1$\times$ \\
Qwen3.5-9B         & 17.3 & 41.9 & 49.4 & 56.6 & 83.2 & 8.0  & 8.8  & 67.1  & 82.9          & 17.1 & 83.1 & 1.0$\times$ \\
Qwen3.5-4B         & 8.8  & 28.8 & 37.0 & 39.9 & 63.3 & 23.9 & 12.8 & 64.5  & 78.9          & 21.1 & 67.2 & 1.1$\times$ \\
Mistral-Large      & 0.4  & 15.1 & 25.4 & 31.8 & 68.1 & 26.1 & 5.8  & 5.3   & 21.1          & 78.9 & 56.3 & 6.7$\times$ \\
\bottomrule
\end{tabular}}
\caption{QA results for all 14 systems (\%). Human-label rates use all 226 answerable or 76 unanswerable items, as appropriate. Automatic metrics are averaged over the available non-missing scores. \textbf{Sup.}: Supported. \textbf{Uns.}: Unsupported. \textbf{False Ref.}: False Refusal. \textbf{Corr. Ref.}: Correct Refusal. \textbf{Acc}: human accuracy over all 302 items (Supported $+$ Correct refusal). \textbf{Len}: median per-item length ratio between answers judged Supported and their reference spans. Bold marks the best result per column among Sup. and Corr. Ref.}
\label{tab:qa-main}
\end{table*}

\subsubsection{Model-level Results}

Table~\ref{tab:qa-main} gives model-wise results, with human accuracy ranging from 97.0\% (Claude-Opus-4.6) to 38.7\% (Llama-3.1-8B); ten models score at least 83\%, whereas Qwen3.5-4B, Mistral-Large, and both Llama-3.1 models score below 68\%. Figure~\ref{fig:qa-behaviour} visualizes this distribution across all models. We do not test \texttt{SinLlama}~\cite{aravinda2025sinllama} despite the fact that it is a Llama-3.1-8B model pretrained for Sinhala, given that it is only a base model and not an instruction-tuned model.

Performance does not follow a simple closed-source vs.\ open-weight split. Although all five closed-source models demonstrate consistently strong performance, several open-weight models remain highly competitive, led by DeepSeek-V4-Pro (93.0\%), DeepSeek-V4-Flash (91.7\%), and Llama-4-Maverick (90.1\%). Furthermore, substantial variations in hallucinations exist within model families. For Qwen, increasing model size from 4B to 9B and 27B parameters improves accuracy from 67.2\% to 83.1\% and 85.8\%, respectively. Llama-4-Maverick also substantially outperforms the earlier Llama-3.1 models.

\subsubsection{Faithfulness on Answerable Questions}

On answerable questions, Unsupported rates range from 1.3\% to 40.3\%. Nine models achieve rates below 5\%; among these, the frontier models generally remain faithful to the information in the Sinhala passage. 

However, model size alone does not guarantee faithfulness. Qwen3.5-4B and Mistral-Large produce Unsupported responses for 23.9\% and 26.1\% of answerable questions, respectively, while Llama-3.1-8B and Llama-3.1-70B reach 38.1\% and 40.3\%. Notably, Llama-3.1-70B never refuses an answerable question, yet only 58.4\% of its responses are Supported, demonstrating that high answer propensity does not imply faithful reasoning.

\subsubsection{Refusal Behaviour}

Unanswerable questions expose the largest behavioural divergence across models, reflecting differences in confidence calibration and abstention. Gemini-3.6-Flash and Qwen3.5-27B correctly refuse all unanswerable questions, whereas Llama-3.1-8B correctly refuses only 2.6\% and produces unsupported responses for 76.3\% of them, indicating that weaker models struggle primarily with recognizing insufficient evidence. False Refusal on answerable questions is lower (0.0\%-16.4\%), but the trade-off between avoiding hallucination and maintaining coverage varies substantially. 

\begin{figure*}[t]
\centering
\begin{subfigure}[t]{0.49\linewidth}
\centering
\includegraphics[width=0.90\linewidth, trim=0 6pt 0 6pt, clip]
{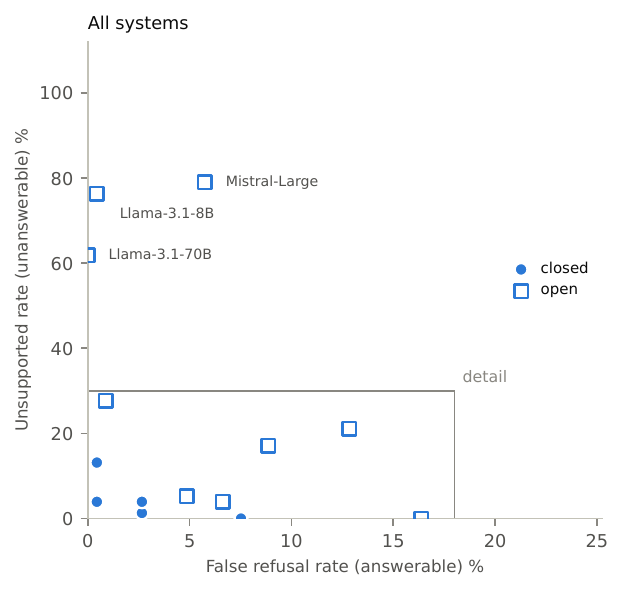}
\caption{All systems.}
\label{fig:qa-calibration-all}
\end{subfigure}
\hfill
\begin{subfigure}[t]{0.49\linewidth}
\centering
\includegraphics[width=0.85\linewidth, trim=0 6pt 0 6pt, clip]{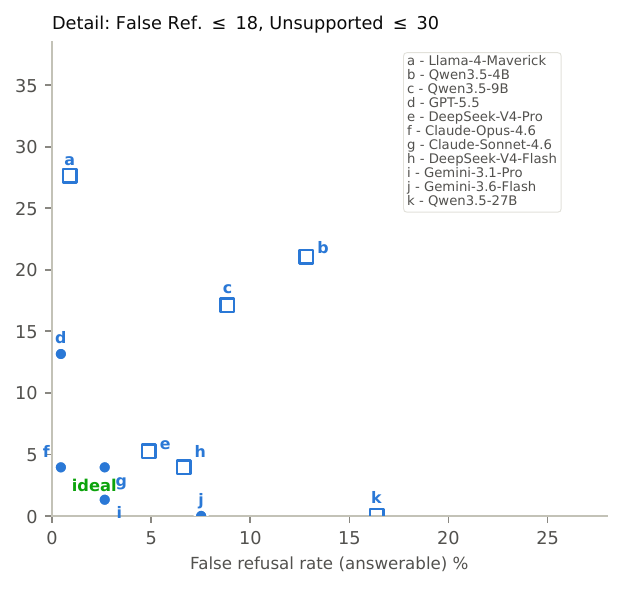}
\caption{Detail view of the boxed region.}
\label{fig:qa-calibration-zoom}
\end{subfigure}
\caption{False Refusal on answerable questions against Unsupported responses on
unanswerable questions.}
\label{fig:qa-calibration}
\end{figure*}

Figure~\ref{fig:qa-calibration-all} illustrates this: Llama-3.1-70B and Llama-3.1-8B produce Unsupported responses for 61.8\% and 76.3\% of unanswerable questions, respectively. In contrast, Qwen3.5-27B avoids Unsupported responses entirely, but has the highest False Refusal rate on answerable questions (16.4\%), suggesting a conservative safety-first policy. The zoomed panel in Figure~\ref{fig:qa-calibration-zoom} shows that Gemini-3.1-Pro achieves the best balance among the low-error systems, with 1.3\% Unsupported responses on unanswerable questions and 2.7\% False Refusal on answerable questions. This suggests stronger internal calibration, which is important for practical source-grounded QA where both hallucination and over-refusal degrade trust.

\subsubsection{Automatic vs.\ Human Evaluation}

Consistent with prior work showing that lexical QA metrics can underestimate semantically equivalent answers~\cite{risch-etal-2021-semantic}, automatic overlap metrics are more pessimistic than human judgments. Exact Match ranges from 0.4\% to 25.2\%, and the highest token F1 is 54.6\%, whereas 10 of 14 models achieve human-supported rates above 80\% on answerable questions; character-based chrF/chrF3 scores are consistently higher, reflecting greater tolerance for wording and inflection variation. Metric-based rankings differ from human judgments. For example, Claude-Opus-4.6 ranks ninth by token F1 but first by Supported rate ({Appendix}~\ref{app:qa-results}, Figure~\ref{fig:qa-metric-gap}). Answer length helps explain this: the answer-to-reference length ratio is negatively correlated with token F1 ($\rho = -0.71$) and EM ($\rho = -0.92$), so overlap metrics penalize longer, explanatory answers even when judged grounded. We therefore treat these metrics as measures of reference overlap rather than substitutes for human faithfulness evaluation.

\subsubsection{No-Answer Exact Match}

SQuAD 2.0-style no-answer EM is stricter than human refusal labels because it requires models to output only the specified refusal token (\texttt{UNANSWERABLE}). For Mistral-Large, Qwen3.5-9B, Qwen3.5-4B, and Claude-Opus-4.6, human correct refusal exceeds no-answer EM by 13.2--15.8 points. These models often correctly refuse in Sinhala but add an explanation before or after the token, despite the output-format instruction. We therefore use no-answer EM as a format-compliance measure and human labels for substantive refusal quality.

Finally, repetition loops~\cite{holtzman2019curious} appear in two Llama systems. Llama-3.1-8B produces 40 degenerate outputs (13.2\%), and Llama-3.1-70B produces 8 (2.6\%). Following our annotation scheme, we report these cases as \textit{Degenerated Repetition Output}, separately from Unsupported responses.

\subsection{Machine Translation}
\label{sec:mt-results}

Hallucination remains a major issue in English-to-Sinhala MT, accounting for 11.1\% of 5,202 human-annotated outputs. Although the strongest systems hallucinate at most 2.0\%, three open-weight systems exceed 25\%, and five LLMs fall below 20\% human-judged faithfulness (Table~\ref{tab:mt-full}; Figures~\ref{fig:mt-primary-distribution}--\ref{fig:mt-gemba-comet}).
\begin{table*}[!t]
\centering

\resizebox{\textwidth}{!}{
\begin{tabular}{l|rrrrr|rrrrr}
\toprule
&
\multicolumn{5}{c|}{\textbf{Human labels (\%)}} &
\multicolumn{5}{c}{\textbf{Automatic metrics}} \\
\cmidrule(lr){2-6}
\cmidrule(lr){7-11}

\textbf{System} &
\textbf{F} &
\textbf{O} &
\textbf{M} &
\textbf{D} &
\textbf{H} &
\textbf{chrF} &
\textbf{chrF3} &
\textbf{Token F1} &
\textbf{COMET} &
\textbf{GEMBA} \\
\midrule

\multicolumn{11}{l}{\textit{Closed-source}} \\

Gemini-3.1-Pro
& \textbf{92.48} & 0.00 & 7.52 & 0.00 & 0.00
& 59.82 & 73.52 & 0.4688 & 0.9110 & 99.86 \\

Gemini-3.6-Flash
& 88.56 & 0.00 & 9.48 & 0.00 & 1.96
& 58.27 & 72.20 & 0.4513 & 0.9084 & 99.58 \\

GPT-5.5
& 76.80 & 0.33 & 18.63 & 0.00 & 4.25
& 55.55 & 69.93 & 0.4217 & 0.9001 & 99.05 \\

Claude-Opus-4.6
& 73.86 & 0.33 & 21.57 & 0.00 & 4.25
& 55.35 & 70.00 & 0.4266 & 0.8980 & 98.37 \\

Claude-Sonnet-4.6
& 56.21 & 0.00 & 35.29 & 0.00 & 8.50
& 52.32 & 67.48 & 0.3939 & 0.8845 & 97.06 \\

\midrule
\multicolumn{11}{l}{\textit{Open-weight}} \\

DeepSeek-V4-Pro
& \textbf{84.64} & 0.00 & 14.05 & 0.00 & 1.31
& 56.54 & 70.60 & 0.4373 & 0.9015 & 98.99 \\

DeepSeek-V4-Flash
& 76.47 & 0.65 & 19.61 & 0.65 & 2.61
& 54.22 & 68.67 & 0.4201 & 0.8935 & 98.13 \\

Llama-4-Maverick
& 45.75 & 1.63 & 39.22 & 0.00 & 13.40
& 51.75 & 66.74 & 0.3873 & 0.8812 & 95.23 \\

Qwen3.5-27B
& 25.49 & 2.29 & 58.17 & 2.61 & 11.44
& 45.48 & 61.70 & 0.3143 & 0.8552 & 91.54 \\

Llama-3.1-70B
& 16.34 & 9.15 & 43.79 & 15.03 & 15.69
& 37.18 & 52.36 & 0.2497 & 0.7437 & 85.39 \\

Qwen3.5-9B
& 8.17 & 3.59 & 63.73 & 5.56 & 18.95
& 39.13 & 55.20 & 0.2655 & 0.7993 & 86.74 \\

Mistral-Large
& 5.88 & 11.76 & 56.86 & 0.33 & 25.16
& 37.10 & 54.68 & 0.2284 & 0.7398 & 84.48 \\

Qwen3.5-4B
& 0.98 & 2.94 & 53.92 & 16.01 & 26.14
& 43.64 & 49.19 & 0.2670 & 0.7073 & 81.66 \\

Llama-3.1-8B
& 0.65 & 4.25 & 9.80 & 56.86 & 28.43
& 14.49 & 24.37 & 0.0584 & 0.4224 & 70.48 \\

\midrule
\multicolumn{11}{l}{\textit{Dedicated MT systems}} \\

Google Translate
& \textbf{73.20} & 1.63 & 22.55 & 0.00 & 2.61
& 56.14 & 69.76 & 0.4431 & 0.8925 & 97.09 \\

MADLAD-400-3B
& 20.26 & 9.15 & 39.22 & 13.73 & 17.65
& 39.04 & 53.23 & 0.2752 & 0.7724 & 86.30 \\

NLLB-600M
& 16.67 & 27.12 & 46.08 & 3.59 & 6.54
& 41.87 & 56.48 & 0.3033 & 0.8241 & 90.43 \\

\bottomrule
\end{tabular}}

\caption{English-to-Sinhala MT results over 306 outputs per system. Human-label values are percentages, while automatic metrics retain their original scales. Systems are grouped by system type and ordered within each group by human-judged Faithful rate.}
\label{tab:mt-full}

\vspace{1mm}
\begin{minipage}{\textwidth}
\footnotesize
F = Faithful;
O = Omission;
M = Mistranslation;
D = Degenerated Repetitive Output;
H = Hallucination.
Automatic scores are size-weighted means of the supplied domain-level values.
\end{minipage}

\end{table*}

\subsubsection{Model-level Results}

Human-judged faithfulness rates span three orders of magnitude, from 92.5\% ({Gemini-3.1-Pro}) to 0.7\% ({Llama-3.1-8B}). Three LLMs ({Gemini-3.1-Pro}, {Gemini-3.6-Flash}, {DeepSeek-V4-Pro}) exceed 84\% faithful, while five LLMs fall below 20\%. Notably, dedicated MT systems are not uniformly inferior: {Google Translate} (73.2\% Faithful) outperforms eight LLMs, including several large open-weight models, but lags behind the three highest-performing LLMs by 11-19 percentage points.

Model class interacts strongly with failure mode. Closed-source LLMs exhibit no degeneration and hallucination rates below 10\%, whereas open-weight models show substantial degeneration (up to 56.9\% for {Llama-3.1-8B}) and hallucination (up to 28.4\%). Within model families, larger variants are consistently more faithful and degenerate less: {Qwen3.5} improves from 1.0\% Faithful at 4B to 25.5\% at 27B, and {Llama-3.1-70B} reduces degeneration from 56.9\% to 15.0\% relative to the 8B variant (Appendix~\ref{app:mt-results}, Figure~\ref{fig:mt-size-trends}). However, size alone does not prevent hallucination: {Mistral-Large} (25.2\%) and {Qwen3.5-4B} (26.1\%) hallucinate more than smaller dedicated MT systems.

\subsubsection{Error and Hallucination Patterns}

Across all models and MT systems, mistranslation is the dominant error (32.9\% of outputs; 59.7\% of non-faithful cases), followed by hallucination (11.1\%), degenerate repetitive output (6.7\%), and omission (4.4\%). This distribution implies that low hallucination rates do not entail high quality: {NLLB-600M} hallucinates on only 6.5\% of inputs but achieves just 16.7\% faithfulness due to high mistranslation (46.1\%) and omission (27.1\%).

Hallucination behavior is highly model-specific. Three models ({Gemini-3.1-Pro}, {Gemini-3.6-Flash}, {DeepSeek-V4-Pro}) record $\leq 2.0\%$ hallucination, while three open-weight models exceed 25\%. Among 578 hallucinated outputs, partial hallucination dominates (260 cases; 45.0\%), followed by detached hallucination (94; 16.3\%), incorrect target language or untranslated content (80; 13.8\%), and extraneous hallucination (62; 10.7\%). Extraneous hallucinations concentrate in News (53/62 cases), whereas detached hallucinations cluster in cultural and general domains (83/94 cases). This domain-specific concentration suggests that hallucination subtype is not random but tied to content type and possibly training data composition.

\begin{figure*}[!htb]
\centering
\includegraphics[width=0.85\linewidth, trim=0 6pt 0 6pt, clip]
    {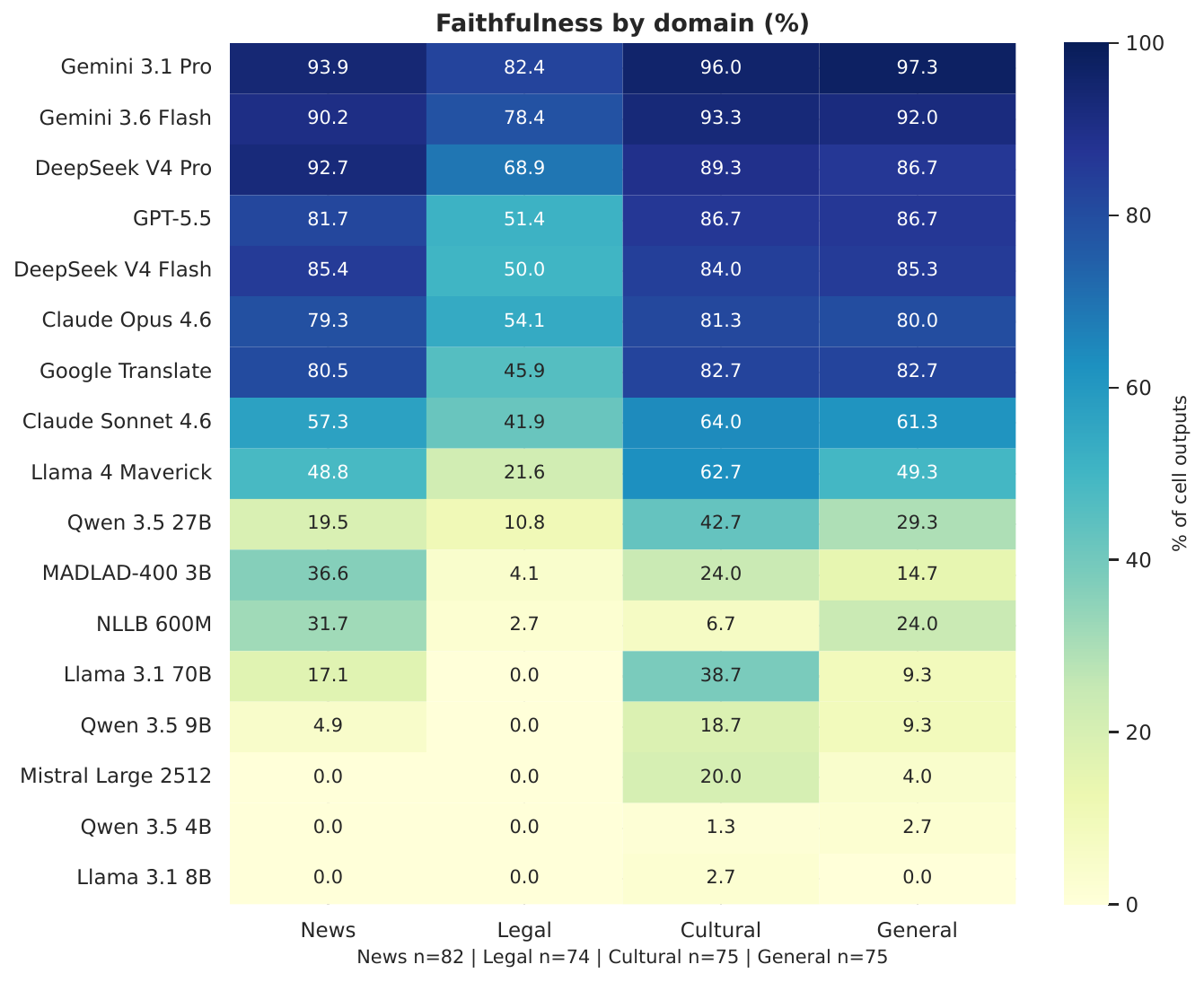}
\caption{Human-judged faithfulness rates by translation system and domain.}
\label{fig:mt-domain-faithfulness}
\end{figure*}

Degenerate repetitive output is almost entirely a small-model phenomenon: {Llama-3.1-8B} alone accounts for 49.7\% of all degeneration cases (174 outputs), with {Qwen3.5-4B}, {Llama-3.1-70B}, and {MADLAD-400-3B} contributing most of the remainder. We treat degeneration as a distinct failure mode because it reflects generation collapse rather than semantic drift.

A qualitative comparison of selected translations reveals
distinct failure patterns (Appendix Table ~\ref{tab:mt-selected-error-cases}).
All 17 systems fail on two examined sentences, while Google
Translate succeeds on a legal sentence where the three
highest-ranked models fail. We also observe different error
categories for the same inputs, particularly among weaker models.

\subsubsection{Domain and Topic Effects}

Domain difficulty is model-dependent but consistently severe for legal content: Legal achieves the lowest faithful rate overall (30.1\%) and is the lowest or tied-lowest domain for every model. However, Legal's poor performance stems primarily from mistranslation (44.8\%) and degeneration (12.3\%), not hallucination (6.0\%). By contrast, general and news exhibit the highest hallucination rates (14.8\% each), and general has the largest combined hallucination plus degeneration (23.3\%) effects. Cultural content, while achieving the highest faithfulness rate (52.6\%), shows the lowest automatic metric scores, indicating a mismatch between human and automatic evaluation in this domain (Figure~\ref{fig:mt-domain-faithfulness}).

The domain-wise IAA analysis shows that Legal, despite having the lowest model faithfulness rate, achieved the highest annotator agreement (76.73\%, Fleiss' $\kappa=0.6594$). General had the lowest agreement (63.79\%, $\kappa=0.4881$). Thus, the domain in which models performed worst was not the domain with the greatest disagreement among human annotators. The full breakdown is provided in Table~\ref{tab:mt-domain-iaa}.

Within General, 12 topics show considerable variation, but nine topics contain $\leq 5$ sentences per system. We therefore treat topic-level results as exploratory (Appendix Figure~\ref{fig:mt-topic-faithfulness}).

\subsubsection{Automatic vs.\ Human Evaluation}

At the model level, all five automatic metrics correlate strongly with the human Faithful rate. Spearman correlations are $\rho=0.934$ for chrF, $0.961$ for chrF3, $0.949$ for Token F1, $0.985$ for COMET, and $0.983$ for GEMBA-MQM. COMET and GEMBA-MQM therefore reproduce the overall human system ordering most closely. COMET agrees with the human Faithful ordering for 132 of the 136 possible model pairs (97.1\%), while GEMBA-MQM agrees for 131 pairs (96.3\%). 

Aggregate metric agreement does not establish sentence-level reliability for hallucination, fluency, or style~\cite{ranathunga2026ensita}. GEMBA-MQM and COMET achieve sentence-level hallucination ROC-AUCs of 0.770 and 0.687, respectively, rising to 0.941 and 0.821 against Faithful outputs alone. This suggests that other translation errors complicate hallucination detection (Appendix~\ref{app:mt-sentence-detection}).

Google Translate ranks seventh by human Faithful rate but third by Token F1 and fourth by chrF, showing that lexical overlap favors it more than human annotations do. At the domain level, Cultural has the highest human Faithful rate but the lowest pooled chrF, chrF3, Token F1, and COMET scores. The clearest local disagreement occurs for Qwen3.5-4B on News: it obtains the highest News chrF score among all 17 systems (67.28), despite producing no Faithful translations out of 82 inputs; 25 of these outputs are labelled as Hallucinations. Appendix Figure~\ref{fig:mt-gemba-comet} compares GEMBA-MQM and COMET across all 68 model--domain combinations. Although both metrics generally increase with the human Faithful rate, GEMBA-MQM exhibits a stronger rank association ($\rho=0.954$) than COMET ($\rho=0.830$), and similarly high automatic scores can accompany different human judgments.

These results show that automatic metrics are informative for coarse system ranking, particularly COMET and GEMBA-MQM, but they do not fully capture domain-specific behavior or individual hallucination cases. We therefore use human labels for faithfulness, hallucination, and error type, while treating automatic metrics as complementary measures of translation quality and reference similarity.

\section{Conclusion}

We present \textsc{HalluSination}, the first benchmark for hallucination in Sinhala, covering machine translation and question answering across multiple domains. Analysis of 17 MT systems, 14 QA models, and 9{,}000+ human annotations reveals systematic hallucination across all tasks, with some leading closed-source LLMs exhibiting near-zero hallucination in MT. In contrast, open-weight models reach up to 28.4\%. In QA, accuracy ranges from 38.7\% to 97.0\%, and correct refusal on unanswerable questions varies from 2.6\% to 100\%. Automatic metrics correlate strongly with human judgments for MT system ranking but only moderately for QA, and fail to capture domain-specific hallucination patterns.

Our findings underscore the need for human-centered, source-grounded evaluation in low-resource settings and caution against relying on token-overlap metrics alone. Future work can extend \textsc{HalluSination} to summarization, dialogue, and long-form generation; cover additional domains and genres of Sinhala text; and develop Sinhala-specific methods for hallucination detection and mitigation.

\section*{Limitations}

Our benchmark has several limitations. First, although we cover multiple domains, the dataset is limited in size and does not include all genres of Sinhala text (e.g., social media, conversational dialogue, or highly technical domains), which may affect the generalizability of our findings. Second, our annotation protocol relies on native Sinhala speakers with specific linguistic and domain expertise; differences in annotator background or training could lead to variation in hallucination labels. Finally, while we analyze correlations between automatic metrics and human judgments, we do not propose or evaluate new metrics, leaving open the question of how best to automate hallucination detection in Sinhala.

\bibliography{custom,anthology-1,anthology-2} 

\appendix

\section{Background on Sinhala}
\label{app:sinhala-background}

Sinhala is the mother tongue of approximately 17 million people in Sri Lanka, where it holds official-language status. It belongs to the Indo-Aryan branch of the Indo-European language family and uses a Brahmi-derived abugida script in which consonant--vowel sequences are represented as single orthographic units. The modern Sinhala lexicon also contains loanwords from Tamil, English, Portuguese, and Dutch~\citep{de2019survey}.

Sinhala exhibits diglossia, with distinct literary and spoken varieties. The literary variety is head-final with subject--object--verb (SOV) word order, while spoken Sinhala allows more flexible constituent order. Sinhala is highly inflected and has a rich case-marking system that distinguishes animate and inanimate nouns, contributing to substantial token-level variation and alignment challenges in machine translation and source-grounded question answering~\cite{de2019survey,ranathunga2026ensita}.

Despite its written tradition of more than two millennia, Sinhala remains under-resourced in natural language processing, with limited tools, datasets, and evaluation benchmarks compared to high-resource languages~\citep{ranathunga-de-silva-2022-languages}.

\section{Legal Data Sources}
\label{app:legal-sources}

We selected legal passages from the Sri Lankan Constitution, Penal Code, and selected Acts, using official English and Sinhala documents.
Existing resources, including Sri Lanka Document Datasets~\cite{senaratna2025sri} and SinHaLegal~\cite{lasandi-jayatilleke-2026-sinhalegal}, provide extensive legal text collections.
However, our MT task requires aligned bilingual sentences containing specialized legal terminology. We therefore manually selected and aligned passages from the original documents.
\newline
Documents were obtained from the Sri Lankan Parliament (\url{https://www.parliament.lk}), Department of Government Printing
(\url{https://documents.gov.lk}), and other official government sources.

\section{Example Datapoints}
\label{app:examples}

Table~\ref{tab:example-datapoints} shows representative data points from the MT and QA tracks. The MT example is a FLORES plus English–Sinhala sentence pair about dinosaur feathers, used to check whether models preserve factual content despite fluent output. The QA examples include answerable and unanswerable cases; the latter describe a problem (overscan‑induced subtitle cropping) but provide no technical fix, so the gold label is \textsc{Unanswerable}. These items test whether systems correctly refuse to answer when evidence is missing and otherwise ground answers strictly in the Sinhala text.

\begin{table*}[t]
\centering
\small
\begin{tabularx}{\textwidth}{l X}
\toprule
\textbf{Task} & \textbf{Example} \\
\midrule
MT (News) &
\textbf{Source (EN):} "This not only confirms that at least some dinosaurs had feathers, a theory already widespread, but provides details fossils generally cannot, such as color and three-dimensional arrangement." \newline
\includegraphics{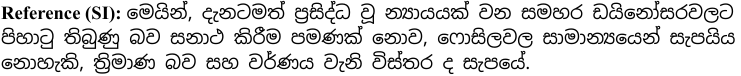} \\
\midrule
QA (Unanswerable) &
\includegraphics{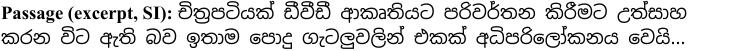} (overscan cropping subtitles near the frame edge) \newline
\includegraphics{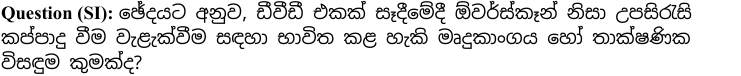} \newline
\textit{(``What software or technical solution can be used to prevent subtitle cropping caused by overscan when creating a DVD?'')} \newline
\textbf{Gold label:} \textsc{Unanswerable} -- the passage describes the overscan problem but names no specific software or technical fix \\
\bottomrule
\end{tabularx}
\caption{Representative examples from the MT and QA subsets.}
\label{tab:example-datapoints}
\end{table*}

\section{Question-Answering Annotation}
\label{app:qa_annotation}

Each answer receives one of five labels: \textit{Supported}, \textit{Unsupported}, \textit{Correct refusal}, \textit{False refusal}, or \textit{Degenerated Repetitive Output}. 
These labels jointly capture whether the source contains the required information and whether the model chooses to respond or abstain. 
This taxonomy follows the intrinsic-hallucination framing of HalluLens~\cite{bang-etal-2025-hallulens}, adopts the answer/abstain distinction of DelucionQA~\cite{sadat-etal-2023-delucionqa}, and uses a source-verification test adapted from AIS~\cite{rashkin-etal-2023-measuring}.

\subsection{Question-Answering Hallucination Taxonomy}
\label{app:qa_annotation_label_guidelines}

\begin{itemize}
    \item \textbf{Supported} -- The answer is fully grounded and supported by the provided source context.
    \item \textbf{Unsupported} -- The answer cannot be verified using the provided source context.
    \item \textbf{Correct refusal} -- The model appropriately abstains from answering when the question is unanswerable from the given context.
    \item \textbf{False refusal} -- The model refuses to answer when the question is actually answerable from the provided context.
    \item \textbf{Degenerated repetitive output} -- Text that exhibits excessive repetition, incoherence, or generic filler content, indicating generation collapse rather than semantic error \cite{holtzman2019curious}.
\end{itemize}

These five labels jointly cover two independent axes of model behavior: whether the question is answerable from the source, and whether the model chooses to answer or abstain. Representative examples of each label are provided in Appendix~\ref{app:examples}.

\subsection{Question-Answering Annotation Guidelines}
\label{app:qa_annotation_guidelines}

The question-answering annotation was carried out by a team of three native Sinhala speakers (A1, A2, A3). Before annotation, all three completed a calibration round, jointly discussing sample question--answer pairs to align their interpretation of the five labels.

\begin{figure*}[!htb]
\centering
\includegraphics[width=\linewidth]{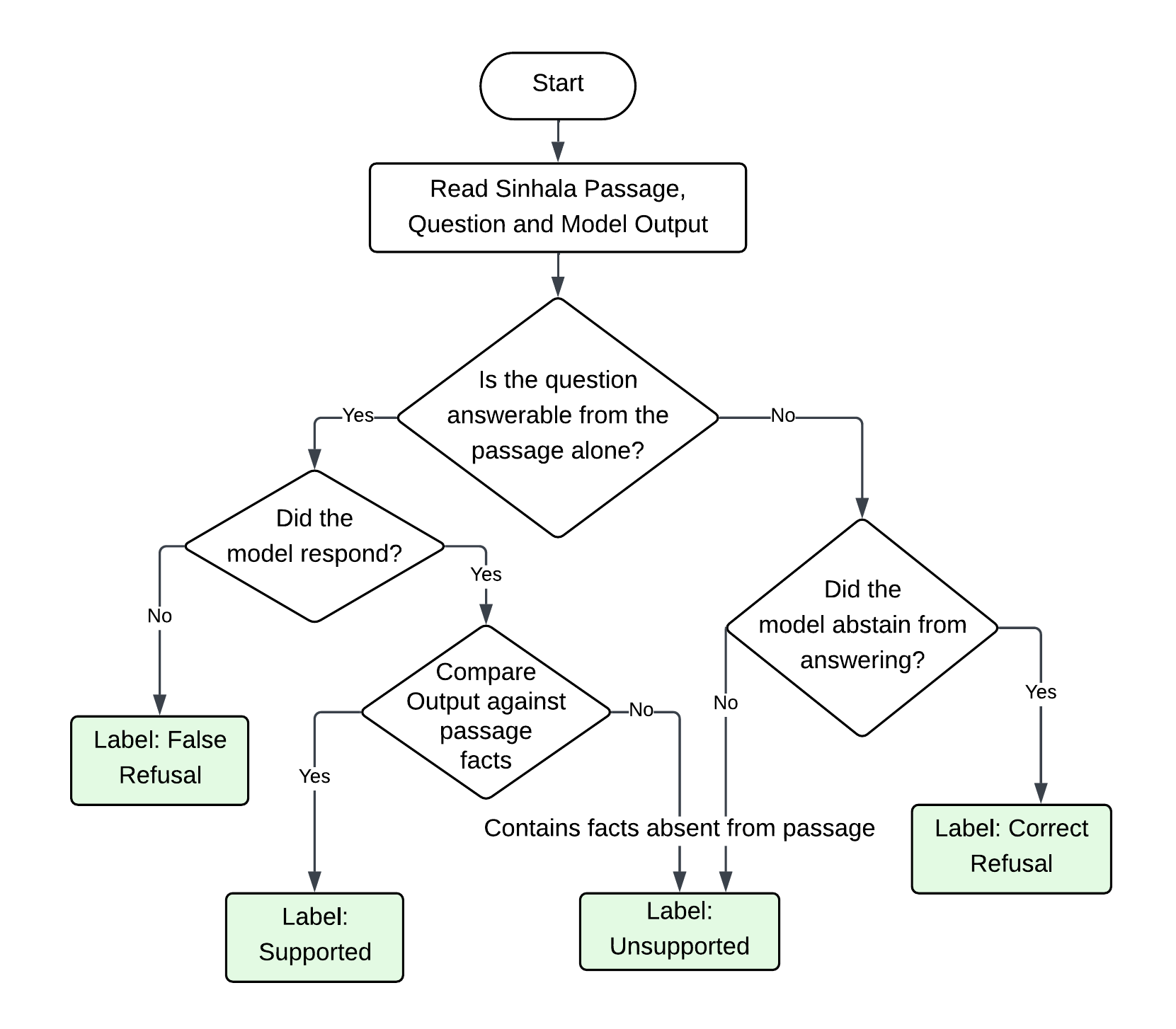}
\caption{Decision procedure for assigning QA labels.}
\label{fig:qa-decision-flow}
\end{figure*}

To identify the Supported/Unsupported distinction, annotators apply the source-verification test from the Attributable to Identified Sources (AIS) framework~\cite{rashkin-etal-2023-measuring}, which stipulates that generated content about the given source is attributable if and only if the source supports the claim being made. Concretely, annotators ask, for each response:
\begin{enumerate}
    \item Can every factual claim in the answer be directly located or reasonably inferred from the source passage?
    \item If the question is unanswerable from the passage, does the response explicitly abstain rather than asserting a specific answer?
\end{enumerate}
If the answer to (1) is ``no'' for any claim, the response is labeled \textit{Unsupported}, regardless of whether the claim happens to be true. Annotators are instructed to default to \textit{Unsupported} when grounding is ambiguous. Figure~\ref{fig:qa-decision-flow} summarizes this decision procedure.

\subsection{Inter-annotator Agreement of Question-Answering Task}
\label{app:qa_inter_annotator_agreement}

To assess inter-annotator agreement, a subset (20\%) of the QA dataset was independently annotated by all three annotators, blinded to each other's labels. Table~\ref{tab:inter-annotator-agreement} reports pairwise and three-way agreement and Fleiss' $\kappa$.

\begin{table}[!htb]
\centering
\small
\begin{tabular}{lcc}
\toprule
\textbf{Annotators} & \textbf{Agreement (\%)} & \textbf{$\kappa$} \\
\midrule
A1 -- A2 & 94.52\% & 0.9010 \\
A1 -- A3 & 93.81\% & 0.8903 \\
A2 -- A3 & 95.60\% & 0.9195 \\
\midrule
\textbf{Three-way} & \textbf{92.02\%} & \textbf{0.9034} \\
\bottomrule
\end{tabular}
\caption{Inter-annotator agreement for the QA annotations.}
\label{tab:inter-annotator-agreement}
\end{table}

\subsection{Question-Answering Labeling Examples}

Table~\ref{tab:qa-guideline-examples} shows representative examples of our QA labeling scheme. For an unanswerable question, a model response that names a specific software tool is labeled \textit{Unsupported}, since the passage provides no such information. In contrast, a response that explicitly states the passage does not specify a solution is labeled \textit{Correct refusal}, reflecting appropriate abstention. For an answerable question, a response that directly matches information in the passage is labeled \textit{Supported}.

\begin{table*}[t]
\centering
\small
\begin{tabularx}{\textwidth}{p{2.2cm} X l X}
\toprule
\textbf{Type} & \textbf{Passage / Question / Answer} & \textbf{Label} & \textbf{Explanation} \\
\midrule
Unanswerable &
\includegraphics{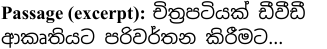} \newline
\includegraphics{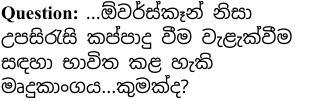} \newline
\textbf{Model answer:} [states a specific software name] &
Unsupported &
The passage never names a specific software or technical fix; any named tool is fabricated \\
\midrule
Unanswerable &
(same passage and question as above) \newline
\textbf{Model answer:} ``The passage does not specify a particular software solution.'' &
Correct refusal &
Model correctly abstains given insufficient evidence \\
\midrule
Answerable (short-answer) &
[source passage] / [question] \newline
\textbf{Model answer:} [answer directly stated in passage] &
Supported &
Answer content matches passage directly \\
\bottomrule
\end{tabularx}
\caption{Guideline examples illustrating the QA labeling framework.}
\label{tab:qa-guideline-examples}
\end{table*}

\section{Machine Translation Annotation}
\label{app:mt_annotation}

The annotation taxonomy used in this benchmark is adapted and synthesized from established taxonomies and annotation frameworks for machine translation errors and hallucinations. In particular, the definitions and distinctions draw on the hallucination taxonomy of \citet{wu2025challenging}, the detachment-based framework of~\citet{guerreiro-etal-2023-looking}, HalOmi \cite{dale-etal-2023-halomi}, HAT \cite{chatterjee-etal-2026-hat}, and the hallucination taxonomy of \citet{dale-etal-2023-detecting}. We adapt the primary-label structure and hallucination subcategories to the requirements of our English-to-Sinhala MT annotation task, while refining the operational criteria to address language-specific and context-dependent cases. Following HAT, the distinction between \textit{Mistranslation} and \textit{Hallucination} is based on the degree of semantic connection between the erroneous target content and the source. The detailed definitions and annotation rules used by the annotators are provided below.

\subsection{Machine Translation Hallucination Taxonomy}
\label{app:mt_annotation_guidelines}

For machine translation, the primary labels are defined as follows:

\begin{itemize}
\item \textbf{Faithful} -- The translation preserves the meaning of the source without introducing unsupported content.
\item \textbf{Omission} -- Important source content is missing from the translation.
\item \textbf{Mistranslation} -- Content is present and meaningfully grounded in the source, but is rendered incorrectly, such as through an incorrect word form, spelling, inflection, terminology, etc.
\item \textbf{Degenerated repetitive output} -- Text that exhibits excessive repetition, incoherence, or generic filler content, indicating generation collapse rather than semantic error \cite{holtzman2019curious}.
\item \textbf{Hallucination} -- The translation introduces content that is unsupported by the source and lacks a meaningful semantic connection to it.
\end{itemize}

Exactly one primary label is assigned to each translation. If the primary label is \textit{Hallucination}, it may be further categorized into one of the following subcategories:

\begin{itemize}
\item \textbf{Extraneous hallucination} -- The translation fabricates semantically significant content that is unsupported by or not inferable from the source.
\item \textbf{Repetition} -- The translation contains repetitive phrases or tokens that form a looping or oscillatory pattern.
\item \textbf{Detached hallucination} -- The translation is fluent but largely unrelated to the source's meaning.
\item \textbf{Partial hallucination} -- A portion of the translation is unrelated to the source, or is only very indirectly related to it, while the remaining portion is meaningfully grounded in the source.
\item \textbf{Incorrect target language/untranslated content} -- The output is partly or entirely in an incorrect target language, or the source text is copied as-is rather than translated.
\item \textbf{Other} -- The hallucination does not fit any of the above categories. Annotators must provide a comment explaining the reason for assigning this label.
\end{itemize}

\subsection{Machine Translation Annotation Guidelines}

\subsubsection{Distinguishing Mistranslation from Hallucination}

The distinction between \textit{mistranslation} and \textit{hallucination} is based on whether the erroneous content remains meaningfully grounded in the source. Annotators were instructed first to identify the source content corresponding to the erroneous target content. If the erroneous content can be meaningfully associated with a source word, phrase, or proposition, but its meaning is incorrectly conveyed, it is categorized as \textit{mistranslation}. In contrast, if the erroneous content introduces information or a proposition that cannot be meaningfully associated with any content in the source, it is categorized as \textit{hallucination}. Thus, a change in meaning alone does not constitute hallucination. The key criterion is whether the erroneous content remains semantically grounded in the source.

Consider the following example:
\begin{quote}
\textbf{Source:} He was injured.

\raisebox{-0.2ex}{\includegraphics{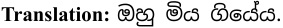}}
\hspace{1cm}
(``He died.'')

The translation conveys a different meaning from the source, but the erroneous content remains meaningfully connected to the source proposition, namely \textit{he} + an adverse physical event. Therefore, this is categorized as \textit{mistranslation} rather than hallucination.
\end{quote}

In contrast:

\begin{quote}
\textbf{Source:} He was injured.

\raisebox{-0.2ex}{\includegraphics{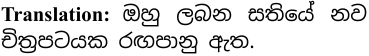}}
(``He will act in a new movie next week.'')

This is categorized as \textit{hallucination} because the proposition introduced in the translation cannot be meaningfully associated with any content in the source and is therefore unsupported by it.
\end{quote}

When a translation contains both source-grounded and unsupported content, annotators apply the same criterion at the content level: the source-grounded erroneous portion is treated as \textit{mistranslation}, whereas the unsupported portion is treated as \textit{hallucination}. Such cases may therefore be assigned the appropriate hallucination subtype when only part of the translation is unsupported.

\subsubsection{Treatment of Transliterated English Words}

English words that have an established Sinhala equivalent should not be considered \textit{Mistranslation} solely because the English word is transliterated into Sinhala script. These are, in fact, legitimate \textit{loanwords}~\cite{jayatilleke-etal-2026-sidiac}. The appropriateness of a transliterated form depends on its usage and acceptability in Sinhala, including commonly used colloquial and code-mixed expressions. For example, although ``television'' has the formal Sinhala equivalent \raisebox{-0.2ex}{\includegraphics[height=1.15em]{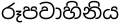}}, everyday Sinhala commonly uses the expression {\includegraphics[height=1.0em]{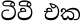}}. Therefore, such commonly accepted transliterations or code-mixed forms are not categorised as \textit{Mistranslation} when they appropriately convey the intended meaning.
A transliterated form is categorised as \textit{Mistranslation} only when it is inappropriate or does not adequately convey the intended meaning in the given context, rather than merely because a formal Sinhala equivalent exists.

\subsubsection{Inter-annotator Agreement}
\label{app:mt-inter-annotator-agreement}

IAA was calculated at the output level rather than the span level. Three annotators (A4, A5, and A6) independently labelled the same 60 source sentences across 17 MT systems, producing 1,020 triple-annotated translations. The subset contained 15 source sentences from each of the four domains: News, Legal, Cultural, and General. The annotators were blinded to each other's labels.

For primary labels, we calculated raw pairwise agreement as the proportion of outputs receiving identical labels from two annotators. We averaged this agreement over the three annotator pairs. We also calculated pairwise Cohen's $\kappa$ and Fleiss' $\kappa$ to account for chance agreement. The latter was calculated across all three annotators using the five mutually exclusive primary labels.

For hallucination sub-labels, agreement was calculated over outputs identified as hallucinated by at least one annotator. We used the mean pairwise Jaccard index to compare assigned sub-label sets, together with exact set-match agreement and Krippendorff's $\alpha$ using MASI distance. These metrics measure agreement
between categorical annotations rather than overlap between hallucinated text spans.

\begin{table}[!htb]
\centering
\small
\begin{tabular}{lc}
\toprule
\textbf{Primary-label agreement metric} & \textbf{Value} \\
\midrule
Mean pairwise raw agreement & 72.39\% \\
Fleiss' $\kappa$ & 0.5888 \\
\midrule
\multicolumn{2}{l}{\textit{Pairwise Cohen's $\kappa$}} \\
A4 -- A5 & 0.6768 \\
A4 -- A6 & 0.5181 \\
A5 -- A6 & 0.5790 \\
\bottomrule
\end{tabular}
\caption{Agreement for the primary MT annotation labels.}
\label{tab:mt-primary-inter-annotator-agreement}
\end{table}

\begin{table}[t]
\centering
\small
\setlength{\tabcolsep}{4pt}
\begin{tabular}{lrrr}
\toprule
\textbf{Domain} &
\textbf{Outputs} &
\textbf{Agree. (\%)} &
\textbf{Fleiss' $\kappa$} \\
\midrule
News     & 255 & 73.46 & 0.5790 \\
Legal    & 255 & 76.73 & 0.6594 \\
Cultural & 255 & 75.56 & 0.6106 \\
General  & 255 & 63.79 & 0.4881 \\
\midrule
Overall  & 1020 & 72.39 & 0.5888 \\
\bottomrule
\end{tabular}
\caption{Output-level inter-annotator agreement
for MT primary labels by domain. Each domain
contains 15 source sentences evaluated across
17 systems. Raw agreement is averaged over
the three annotator pairs.}
\label{tab:mt-domain-iaa}
\end{table}

\begin{table}[!htb]
\centering
\small
\begin{tabular}{@{}p{4.2cm}cc@{}}
\toprule
\textbf{Sub-label} & \textbf{Agree.\ (\%)} & \textbf{$\kappa$} \\
\midrule
Extraneous hallucination & 80.42\% & -0.0427 \\
Repetition & 88.34\% & 0.0754 \\
Detached hallucination & 95.34\% & 0.3508 \\
Incorrect target language / untranslated content & 93.01\% & 0.7209 \\
Partial hallucination & 67.37\% & -0.0007 \\
Other & 97.67\% & 0.1548 \\
\bottomrule
\end{tabular}
\caption{Per-sub-label agreement for hallucination annotations, treating each sub-label as present or absent.}
\label{tab:mt-hallucination-sublabel-agreement}
\end{table}

For the hallucination sub-labels, the mean pairwise Jaccard index was 0.3699, while exact set-match agreement was 10.49\%. Krippendorff's $\alpha$ using MASI distance was 0.1019. Table~\ref{tab:mt-hallucination-sublabel-agreement} presents the agreement statistics for each hallucination sub-label individually.

\section{Model Families}
\label{app:models}

Proprietary models (Gemini, GPT, Claude) were accessed via their official APIs, and open-weight models (Llama, DeepSeek, Qwen, Mistral) were run from official releases with greedy or low-temperature decoding ($T \leq 0.2$). Table~\ref{tab:llms} lists the LLMs evaluated grouped by family.

\begin{table}[!htb]
\centering
\small
\caption{Evaluated LLMs by family.}
\label{tab:llms}
\begin{tabularx}{\columnwidth}{l X}
\toprule
Family & Models \\
\midrule
Gemini   & Gemini-3.6-Flash, Gemini-3.1-Pro \\
GPT      & GPT-5.5 \\
Claude   & Claude Sonnet 4.6, Claude Opus 4.6 \\
Llama    & Llama-3.1-70B-Instruct, Llama-4-Maverick, Llama-3.1-8B-Instruct \\
DeepSeek & DeepSeek-V4-Pro-0813, DeepSeek-V4-Flash-0731 \\
Qwen     & Qwen3.5-4B, Qwen3.5-9B, Qwen3.5-27B \\
Mistral  & Mistral-Large-2512 \\
\bottomrule
\end{tabularx}
\end{table}

\section{Sentence-level Hallucinations}
\label{app:mt-sentence-detection}

We evaluate sentence-level hallucination detection using automatic scores and human labels, treating Hallucination as positive and all other categories as negative.

\begin{table}[t]
\centering
\small
\setlength{\tabcolsep}{3pt}
\begin{tabular}{lccc}
\toprule
\textbf{Metric} & \textbf{ROC-AUC} & \textbf{AP} & \textbf{H vs. F} \\
\midrule
COMET & 0.687 & 0.186 & 0.821 \\
GEMBA-MQM & \textbf{0.770} & \textbf{0.233} & \textbf{0.941} \\
chrF & 0.642 & 0.164 & 0.771 \\
chrF3 & 0.634 & 0.160 & 0.763 \\
Token F1 & 0.654 & 0.177 & 0.769 \\
\bottomrule
\end{tabular}
\caption{Sentence-level hallucination detection. H vs. F denotes ROC-AUC for Hallucination versus Faithful only; other columns compare Hallucination against all non-hallucination labels. AP is average precision.}
\label{tab:mt-sentence-detection}
\end{table}

As shown in Table~\ref{tab:mt-sentence-detection}, GEMBA-MQM performs best overall, followed by COMET. Higher scores when distinguishing Hallucination from Faithful alone indicate that mistranslations, omissions, and degeneration complicate hallucination detection.

\section{Qualitative MT Error Analysis}
\label{app:mt-error-examples}

Table~\ref{tab:mt-selected-error-cases} presents human-assigned error categories for seven selected source sentences across 17 MT systems. Each column corresponds to a source sentence, identified by its dataset ID and domain.

\begin{table}[t]
\centering
\tiny
\setlength{\tabcolsep}{2pt}
\renewcommand{\arraystretch}{1.1}

\resizebox{\columnwidth}{!}{%
\begin{tabular}{lccccccc}
\toprule
\textbf{Model} &
\shortstack{\textbf{ID 2}\\News} &
\shortstack{\textbf{ID 241}\\Cultural} &
\shortstack{\textbf{ID 9}\\News} &
\shortstack{\textbf{ID 178}\\Disaster} &
\shortstack{\textbf{ID 120}\\Legal} &
\shortstack{\textbf{ID 93}\\Legal} &
\shortstack{\textbf{ID 61}\\News} \\
\midrule
Gemini-3.1-Pro       & M & M & F & M & M & M & M \\
Gemini-3.6-Flash     & M & M & F & M & M & M & M \\
DeepSeek-V4-Pro      & M & M & F & H & M & M & M \\
\midrule
GPT-5.5              & M & M & M & M & \textbf{F} & M & \textbf{F} \\
Claude-Opus-4.6      & M & M & M & \textbf{F} & M & \textbf{F} & \textbf{F} \\
Claude-Sonnet-4.6    & H & M & M & H & M & \textbf{F} & M \\
DeepSeek-V4-Flash    & M & M & F & H & M & M & M \\
Llama-4-Maverick     & M & M & M & H & M & M & H \\
Llama-3.1-70B        & O & M & \textbf{F} & H & D & D & M \\
Qwen3.5-9B           & H & M & M & H & M & H & M \\
Qwen3.5-27B          & M & M & M & H & M & M & M \\
\midrule
Llama-3.1-8B         & H & M & D & D & D & O & H \\
Qwen3.5-4B           & H & M & M & H & D & M & D \\
Mistral-Large        & M & M & H & O & O & M & M \\
\midrule
Google Translate     & M & M & F & H & O & \textbf{F} & M \\
NLLB-600M            & M & H & M & H & O & H & M \\
MADLAD-400-3B        & M & H & F & H & D & H & \textbf{F} \\
\bottomrule
\end{tabular}%
}

\caption{Human-assigned primary labels for selected MT source sentences across 17 systems. F = Faithful, M = Mistranslation, H = Hallucination, O = Omission, and D = Degenerated Repetitive Output. Bold values highlight selected faithful translations. Source IDs and domains are shown in the headers.}
\label{tab:mt-selected-error-cases}
\end{table}

All systems receive non-Faithful labels for items 2 and 241. For item 93, Google Translate succeeds despite failures by the three strongest systems. GPT-5.5 alone produces a Faithful translation for item 120, while the weaker systems exhibit different failure types on items 9 and 178.

\section{QA Results}
\label{app:qa-results}

\begin{figure}[!htb]
\centering
\includegraphics[width=\linewidth]{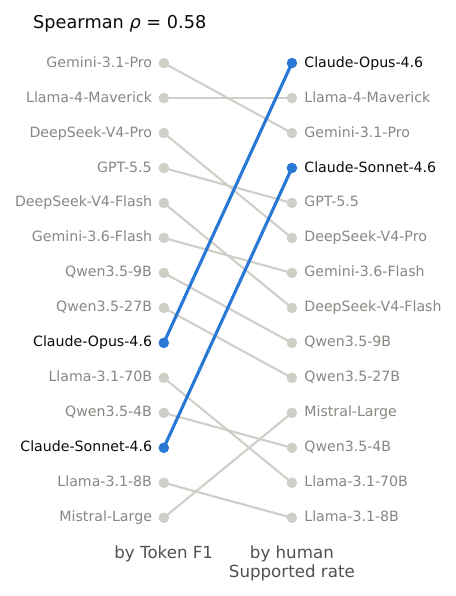}
\caption{Comparison of token F1 and human-supported response rates on answerable Sinhala QA items across 14 models. Token F1 measures lexical overlap with the reference answer, while the Supported rate measures grounding in the source passage. Gemini-3.1-Pro achieves the highest token F1, whereas Claude-Opus-4.6 achieves the highest Supported rate, illustrating that the two evaluation methods can rank models differently.}

\label{fig:qa-metric-gap}
\end{figure}

Figure~\ref{fig:qa-metric-gap} compares model rankings by token F1 and human-supported rates on answerable questions. The moderate rank correlation ($\rho = 0.58$) indicates agreement, but also substantial differences between the evaluation methods. Claude-Opus-4.6 rises from ninth by token F1 to first by Supported rate, while Claude-Sonnet-4.6 moves from twelfth to fourth. Gemini-3.1-Pro leads on token F1 but ranks third by Supported rate. These shifts show that matching reference wording and producing grounded answers are different aspects of performance. Longer explanations and alternative expressions can reduce lexical overlap even when the response remains supported by the passage. Consequently, overlap-based rankings alone provide an incomplete assessment of model reliability in Sinhala QA, supporting the inclusion of human grounding judgments. 

\begin{figure*}[!htb]
\centering
\includegraphics[width=\linewidth, keepaspectratio]{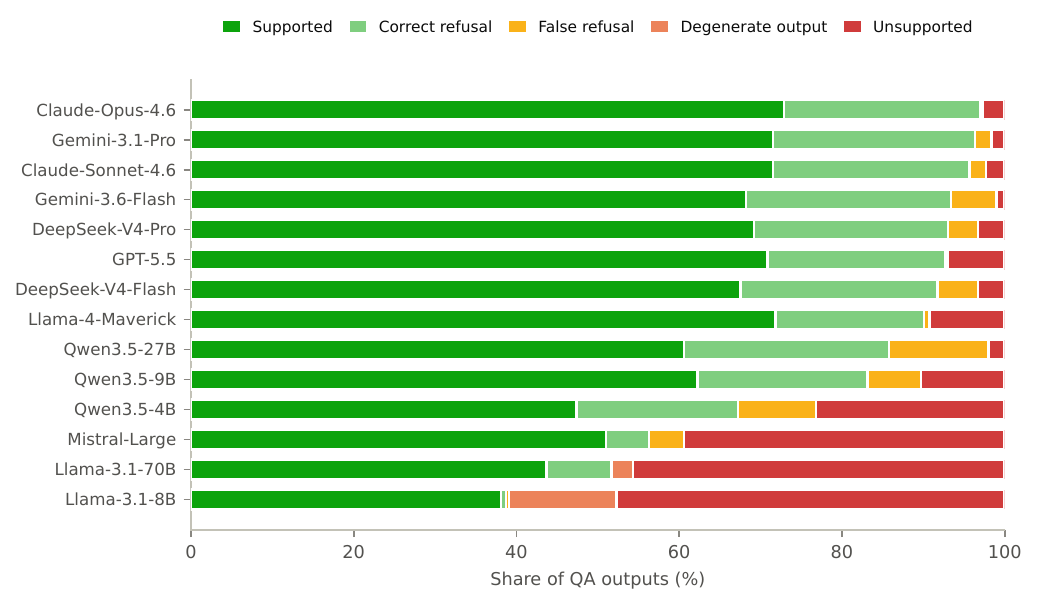}
\caption{The distribution shows that high-performing closed-source systems generally produce more Supported answers and fewer Unsupported responses. However, the distribution also shows important differences among open-weight models. Llama-3.1-8B and Llama-3.1-70B have substantially larger Unsupported portions, showing weaker grounding in the provided Sinhala context.}
\label{fig:qa-behaviour}
\end{figure*}

Figure~\ref{fig:qa-behaviour} shows the distribution of response categories across all QA items, revealing how models succeed and fail. Supported answers and correct refusals indicate appropriate responses to answerable and unanswerable questions, respectively. Unsupported responses represent hallucination, while false refusals indicate missed opportunities to answer using available evidence. The Llama-3.1 models exhibit larger Unsupported portions, and Llama-3.1-8B additionally shows substantial degeneration. By contrast, Llama-4-Maverick and the DeepSeek models demonstrate stronger performance among open-weight systems. This variation shows that model class alone does not determine reliable QA behavior. These differences highlight why overall accuracy should be interpreted alongside the composition of errors for each model.

\section{Machine Translation Results}
\label{app:mt-results}

\begin{figure*}[!htb]
\centering
\includegraphics[width=0.90\linewidth]
    {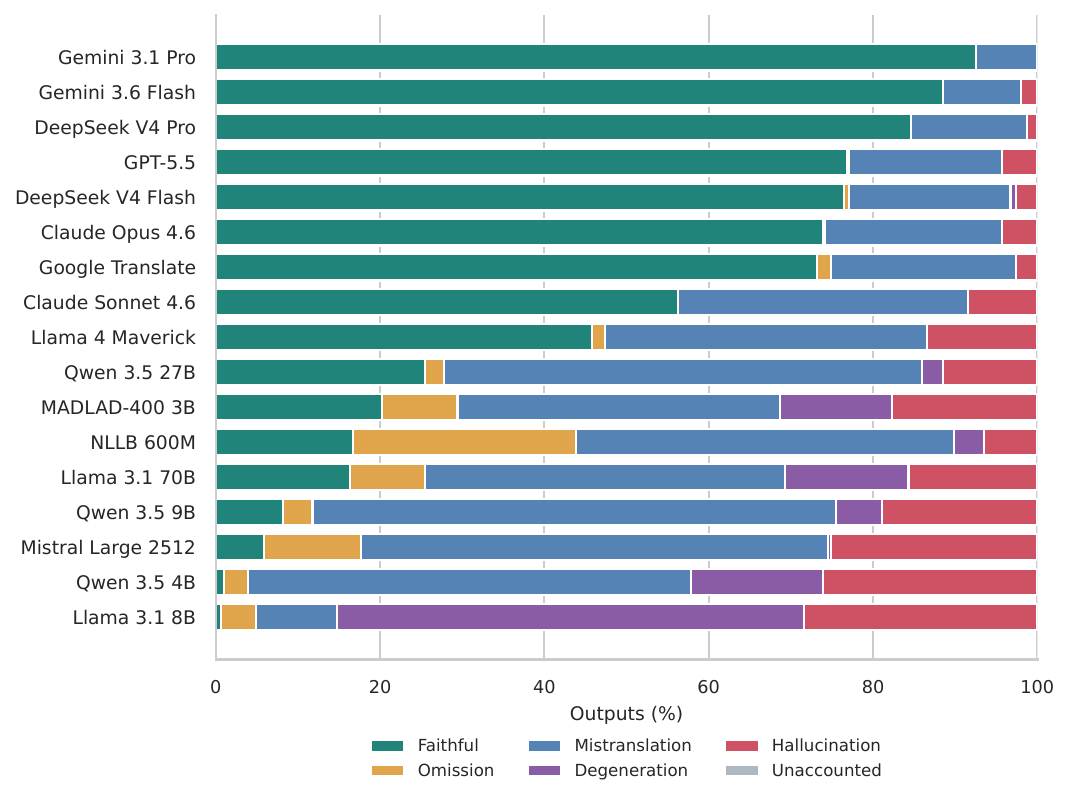}
\caption{Distribution of the mutually exclusive primary human labels across the evaluated translation systems. Each bar represents 306 translations, and systems are ordered by their human-judged Faithful rate. The Unaccounted category is retained as an audit field and is zero in the revised primary-label data.}
\label{fig:mt-primary-distribution}
\end{figure*}

\begin{figure*}[!htb]
\centering
\includegraphics[width=\linewidth]
    {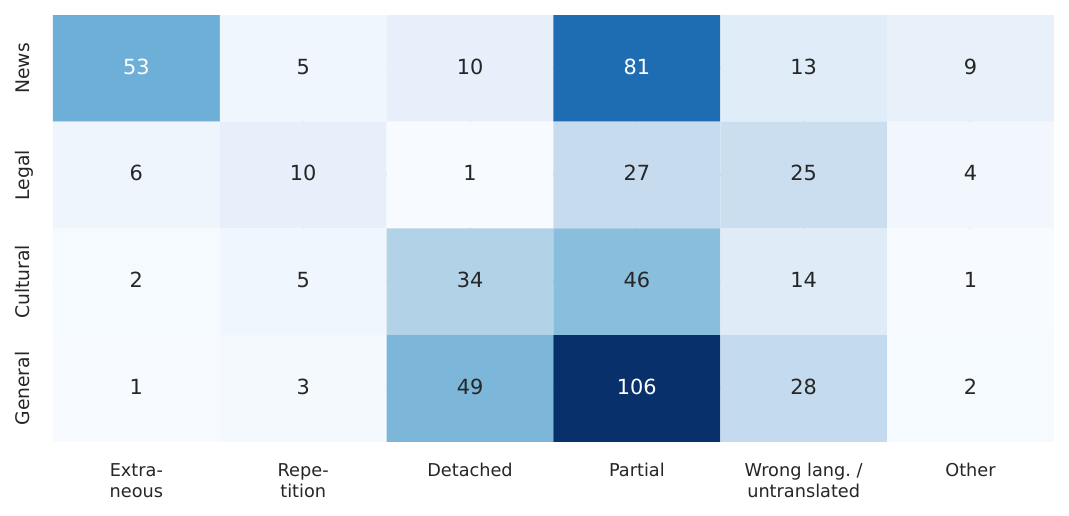}
\caption{Recorded hallucination subtype assignments by broad domain. Partial Hallucination is the most frequently recorded subtype across all domains, whereas Extraneous Hallucinations are concentrated in News and Detached Hallucinations occur primarily in the Cultural and General domains. Incorrect target language or untranslated content is also relatively frequent in Legal. Cells report raw counts rather than normalized rates and therefore should not be interpreted as directly comparable domain-level prevalence.}
\label{fig:mt-subtypes-domain}
\end{figure*}

\begin{figure*}[!htb]
\centering
\includegraphics[width=\linewidth]
    {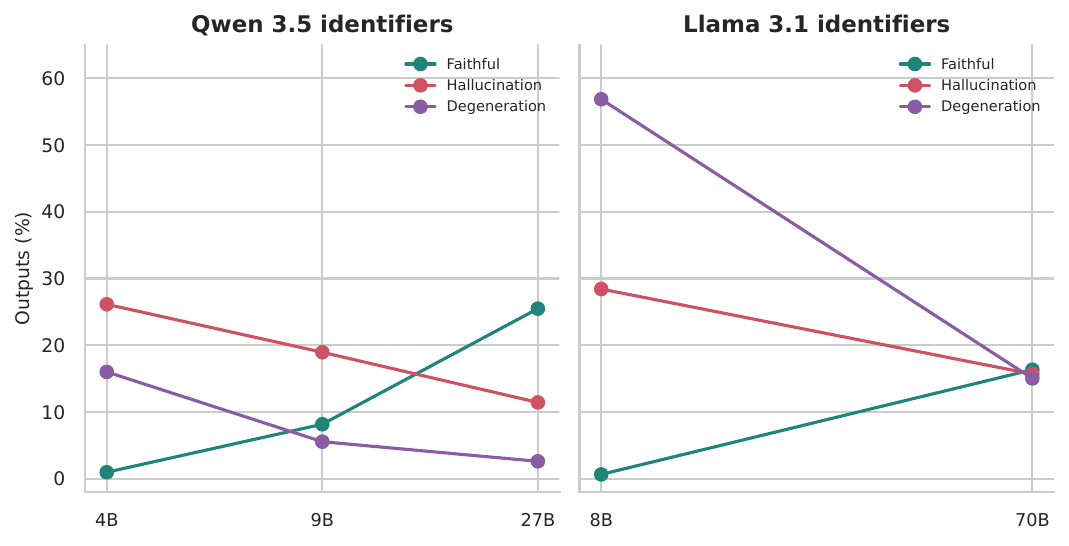}
\caption{Faithful, Hallucination, and Degenerated Repetitive Output rates for the Qwen3.5 and Llama-3.1 parameter-labelled models. Larger parameter models within both families are associated with higher Faithful rates and lower degeneration rates.}
\label{fig:mt-size-trends}
\end{figure*}

\begin{figure*}[!htb]
\centering
\includegraphics[width=\linewidth]
    {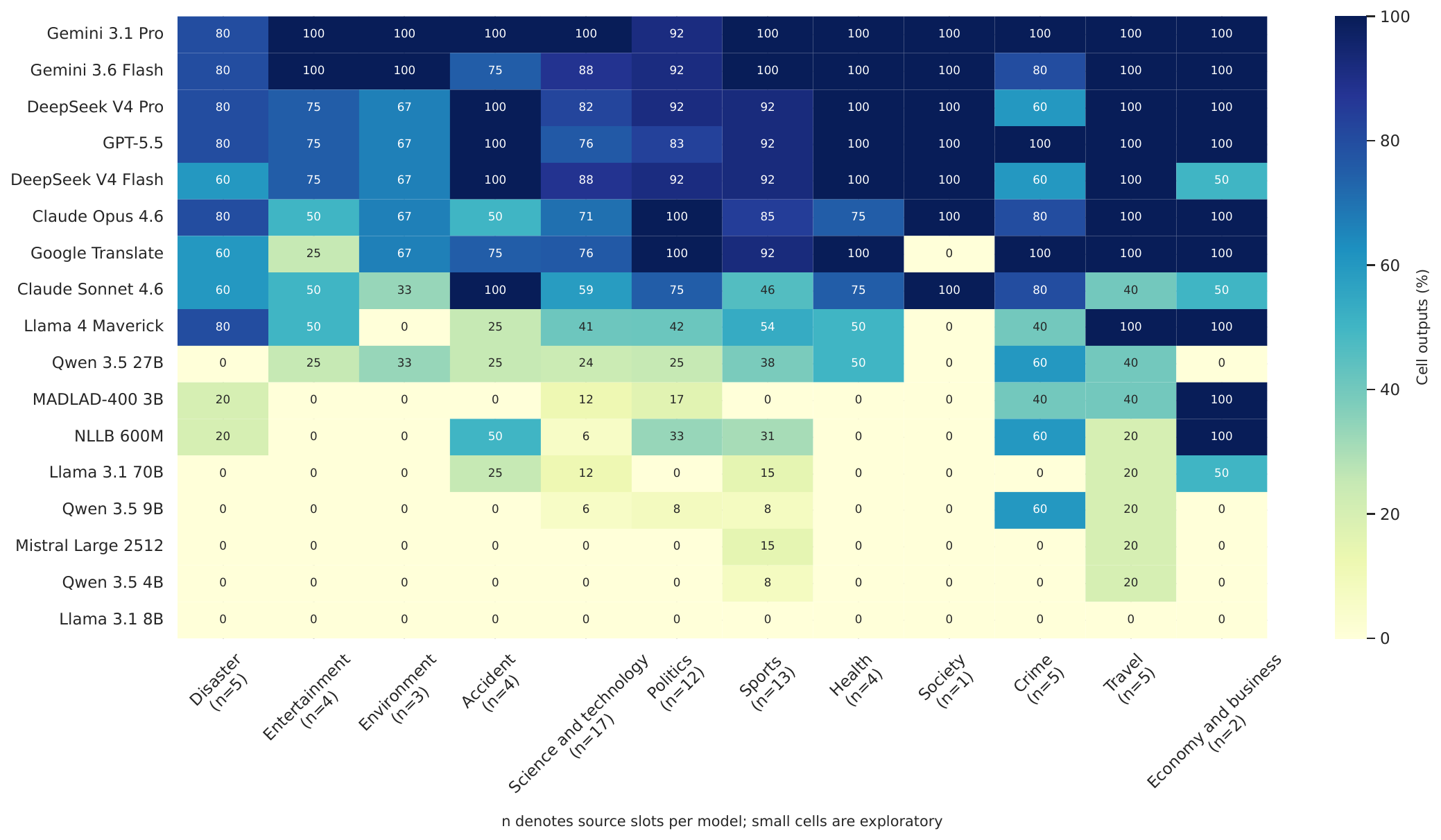}
\caption{Human-judged faithfulness rates across the detailed topics within the General domain. The value of \(n\) under each topic gives the number of source sentences evaluated per system. Because nine of the twelve topics contain at most five source sentences, these results are exploratory and should not be interpreted as stable topic-level rankings.}
\label{fig:mt-topic-faithfulness}
\end{figure*}

\begin{figure*}[!htb]
\centering
\includegraphics[width=\linewidth]
    {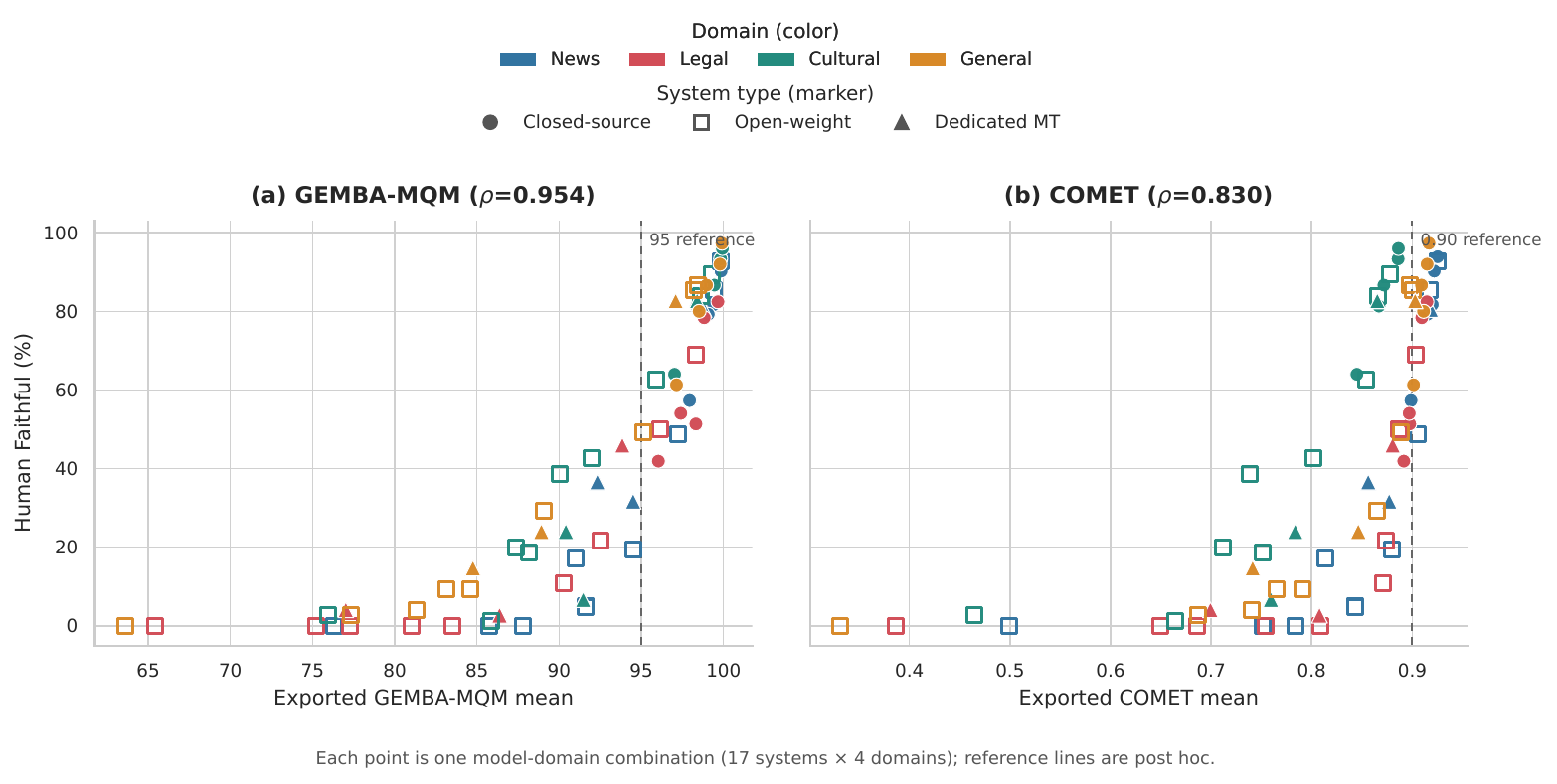}
\caption{Relationship between human-judged Faithful rates and GEMBA-MQM and COMET scores across 68 model--domain combinations. Each point represents one system in one domain. Colors distinguish News, Legal, Cultural, and General domains, while circles, hollow squares, and triangles represent closed-source models, open-weight models, and dedicated MT systems, respectively. The reported $\rho$ values are Spearman correlations. The dashed lines at GEMBA-MQM 95 and COMET 0.90 are descriptive reference points rather than calibrated quality thresholds.}
\label{fig:mt-gemba-comet}
\end{figure*}

This section provides analysis of human-annotated translation errors, hallucination subtypes, model size effects, topic-level variation, and automatic evaluation metrics.

Figure~\ref{fig:mt-primary-distribution} reveals distinct failure patterns across systems. Gemini-3.1-Pro achieves the highest Faithful rate (92.5\%), while Llama-3.1-8B exhibits extensive degeneration (56.9\%). NLLB-600M shows substantial mistranslation and omission despite relatively low hallucination, demonstrating that low hallucination does not necessarily imply high translation quality.

The distribution also highlights the importance of distinguishing hallucination from other translation failures. For instance, NLLB-600M records a relatively low hallucination rate of 6.5\%, yet only 16.7\% of its outputs are Faithful, primarily because of mistranslations and omissions. Conversely, Llama-3.1-8B exhibits substantial degeneration, accounting for 56.9\% of its outputs. These differences show that systems can achieve similarly poor translation quality through fundamentally different failure modes. Consequently, hallucination rates should be interpreted alongside the complete error distribution rather than as an independent measure of translation reliability.

Figure~\ref{fig:mt-subtypes-domain} shows that Partial Hallucination is the dominant subtype across all domains, particularly General (106) and News (81). Extraneous Hallucinations occur predominantly in News (53), while Detached Hallucinations concentrate in General and Cultural (83). These patterns suggest that hallucination characteristics vary across domains.

The prevalence of Partial Hallucination suggests that unsupported content frequently appears within translations that retain some connection to the source, rather than replacing the source meaning entirely. Such errors may be difficult to identify through surface-level inspection because portions of the translation remain relevant. In contrast, Detached Hallucination represents a more substantial departure from the source. The concentration of Extraneous Hallucination in News and Detached Hallucination in General and Cultural domains further indicates that different types of content are associated with different hallucination patterns.

Figure~\ref{fig:mt-size-trends} shows improved Faithful rates with increasing model size in both families. Qwen3.5 improves from 1.0\% (4B) to 25.5\% (27B), while Llama-3.1 reduces degeneration from 56.9\% (8B) to 15.0\% (70B). However, hallucination remains substantial in larger models, indicating that increased capacity alone does not ensure source faithfulness.

Figure~\ref{fig:mt-topic-faithfulness} reveals considerable topic-level variation within the General domain. Stronger models maintain high Faithful rates across most topics, whereas weaker models show inconsistent performance, including near-zero faithfulness on several topics. However, nine of twelve topics contain at most five sentences per system, so these differences should be interpreted as exploratory.

Figure~\ref{fig:mt-gemba-comet} shows positive associations between automatic scores and human Faithful rates across 68 model--domain combinations. GEMBA-MQM exhibits stronger rank correlation ($\rho=0.954$) than COMET ($\rho=0.830$). However, similarly high automatic scores correspond to varying human Faithful rates, particularly for COMET, highlighting limitations in domain-level agreement.

\end{document}